# Individual-plant snap bean yield estimation from smartphone RGB images under agrivoltaic shading using canopy traits and frozen DINOv2 embeddings

Justin Jinchuan Zheng[a†], Hansheng Liu[a†], Marcus Wu[b], Haotian Li[c], Anna Stuhlmacher[b], Ana Dyreson[d], Joshua M. Pearce[e,f]*

[a] Department of Robotics, University of Michigan, Ann Arbor, Michigan, USA

[b] Department of Electrical and Computer Engineering, Michigan Technological University, Houghton, Michigan, USA

[c] Department of Statistical and Actuarial Sciences, Western University, London, Ontario, Canada

[d] Department of Mechanical and Aerospace Engineering, Michigan Technological University, Houghton, Michigan, USA

[e] Department of Electrical and Computer Engineering, Western University, London, Ontario, Canada

[f] Ivey School of Business, Western University, London, Ontario, Canada

† These authors contributed equally.

* Corresponding author: Joshua M. Pearce, joshua.pearce@uwo.ca

Emails:

justinjz@umich.edu

hansheng@umich.edu

hongyiwu@mtu.edu

hli2526@uwo.ca

annastu@mtu.edu

adyreson@mtu.edu

## Abstract

Image-based yield estimation for individual plants often relies on costly sensors or visible fruit. This study tested whether repeated smartphone images can estimate seasonal harvested pod mass of individual snap bean (*Phaseolus vulgaris*) plants without detecting pods or fine-tuning vision models. Thirty potted plants in five rows spanning three shading treatments at a single-axis tracking agrivoltaic testbed were photographed from oblique and side views three times weekly over 66 days. Pots were detected with Mask R-CNN and plants were localized with Grounding DINO and segmented with the Segment Anything Model. Processing took approximately 16 s per photograph on a laptop CPU. Predictions from an ordinary least-squares model using oblique-view canopy area and side-view greenness were averaged with those from a ridge regression on principal components of frozen DINOv2 embeddings. The combined model reached $r = 0.84$ and RMSE = 10.8g under leave-one-plant-out cross-validation and $r = 0.83$ and RMSE = 11.3g under leave-one-row-out cross-validation, compared with training-mean baselines of 20.5 and 21.4 g, respectively. The corresponding RMSEs were approximately 44% and 46% of the mean seasonal harvested pod mass (24.34g per plant). Averaging reduced RMSE by 0.2-0.7g relative to the better individual model. The largest errors came from overlapping canopies, background vegetation within masks, and early plant mortality. The results show that low-cost imaging with off-the-shelf vision foundation models can be used to estimate individual-plant yield in pot-based trials such as agrivoltaic shading studies, but future work is needed across other crops, seasons and sites to reduce RMSE.

**Keywords:** computer vision; machine learning; RGB imaging; beans; yield estimation; visual embeddings; agrivoltaics

**Highlights**

- Smartphone photos predicted per-plant snap bean yield without counting a single pod
- Frozen foundation models (SAM, Grounding DINO, DINOv2) needed no fine-tuning
- Fusing canopy traits with DINOv2 embeddings nearly halved error vs. baseline
- Error rose only 0.5 g when whole agrivoltaic shading rows were held out
- A two-trait canopy model beat DINOv2 embeddings on held-out rows

## 1. Introduction

Interest in computer vision in agriculture has rapidly expanded as it provides a non-destructive means of measuring plant traits and monitoring crop development (Murphy et al., 2024). Repeated imaging allows changes in canopy size, structure and color to be quantified and related to biomass and harvested yield. For example, Bendig et al. (2015) combined plant height derived from unmanned aerial vehicle (UAV) imagery with vegetation indices to estimate barley biomass, while Maimaitijiang et al. (2020) integrated red–green–blue (RGB), multispectral and thermal information to predict soybean yield. At the individual-plant scale, Tatsumi et al. (2021) used repeated RGB and multispectral UAV imagery to predict tomato shoot mass, fruit weight and fruit number from structural, spectral and temporal features. Affordable imaging systems have also supported repeated measurements of plant morphology and growth, as demonstrated by the Phenotiki platform for rosette-shaped plants (Minervini et al., 2017).

Some computer vision studies have focused on snap beans and have linked canopy measurements to harvested pod yield at individual-plant and field scales. Hyperspectral canopy reflectance has been used to estimate pod weight of individual greenhouse plants, with separate groups evaluated at early and late harvest stages (Hassanzadeh et al., 2020). Subsequent field research used hyperspectral UAV imagery to estimate plot-level pod yield and examine the influence of observation timing (Hassanzadeh et al., 2021). Combining structural features derived from light detection and ranging (LiDAR) with multispectral imagery further improved snap bean yield estimation relative to the individual sensor models evaluated (Zhang et al., 2025). At substantially lower costs, RGB canopy indices have also been investigated for estimating dry bean seed yield, establishing a precedent for image-based bean assessment while addressing a different harvested product (El-baki et al., 2025). Direct observation of pods presents additional challenges, however, as research on trellised kidney bean identifies foliage occlusion and similar pod and leaf coloration as obstacles to detection (Qi et al., 2025). A practical unanswered question in this line of research is whether repeated RGB photographs can support estimates of seasonal harvested pod mass for individual snap bean plants without requiring every pod to be visible.

How to answer that question depends on the measurements and the crop images. Canopy measurements and pretrained visual representations offer different descriptions of plant appearance. Features such as canopy area, width and greenness summarize selected aspects of visible plant size and color. These features become more challenging to identify in modern agrivoltaics (the combination of solar photovoltaic energy production and agricultural production on the same land) (Widmer et al., 2024). Agrivoltaics is growing rapidly (Chalgynbayeva et al., 2023) because it is both sustainable (Zahrawi and Aly, 2024), offers the opportunity of driving regenerative agriculture (Jamil and Pearce, 2025) and can be highly profitable for farmers (Giri and Mohanty, 2022). One of the most promising types of agrivoltaics is single-axis trackers because the panels can be moved nearly vertically to enable conventional farm equipment to access the land between photovoltaic rows (Jamil et al., 2023). They provide a high energy output per installed unit power (Reasoner and Ghosh, 2022) and are attractive for large-scale open field farming (Jamil and Pearce, 2023). Single-axis tracking can be used for shade-intolerant crops (Berrian et al., 2025). However, dynamic panel movement changes shading patterns across the crops (Willockx et al., 2023), where variable shading also impacts crops images.

To complement measurements of canopy area, width and greenness under these varying light conditions, a pretrained vision model to extract features from the same photographs was also used. DINOv2, released by Meta, learns general-purpose visual features through self-supervised training and supports their use in downstream tasks without updating the pretrained image encoder (Oquab et al., 2024). Agricultural applications include DINOv2 representations for winter wheat yield prediction from image sequences (Chen et al., 2025) and pasture biomass estimation using regression models and an ensemble (Tonu et al., 2026). These applications motivate a hypothesis: combining canopy-only and embedding-only models by averaging their predictions can improve yield estimation under the same validation conditions.

This study tests that hypothesis using repeated smartphone RGB photographs of individual snap bean plants in an agrivoltaic testbed. The proposed approach fits separate regression models to canopy measurements and visual embeddings generated by a frozen pretrained encoder, then combines their predictions using an unweighted mean. The objectives are to evaluate predictive performance using leave-one-plant-out and leave-one-row-out validation, compare the combined model with the canopy-only and embedding-only models and a training-mean baseline, and examine practical limitations associated with overlapping canopies and variation in handheld images. The contributions of this article are: (a) an open-source pipeline that needs no training and uses the pot as its scale reference; (b) a test of frozen foundation embeddings against two interpretable traits under row holdout; (c) evidence that a two-trait model matches DINOv2 when whole rows are held out.

# 2. Materials and methods

## 2.1. Experimental setup and data collection

The experiment was conducted at the Michigan Regional Test Center for Emerging Solar Technologies at Michigan Technological University in Calumet, Michigan, USA (47.169833° N, 88.507323° W) using established Blue Lake bush bean plants supplied by Bonnie Plants. The experiment included 30 potted snap bean plants, labeled B1–B30. Plants B1–B30 were arranged in five rows of six plants. The rows experienced different shading conditions associated with a single-axis tracking-based agrivoltaic installation using controlled pots to isolate soil variability; this paper focuses on the performance of models to predict harvest mass rather than differences in growth between shading conditions. The photovoltaic support pillars were approximately 1.82 m tall. The two heavily shaded plant rows (B7–B18) were 0.83 m from the nearest photovoltaic row. The two moderately shaded plant rows (B1–B6 and B19–B24) were midway between adjacent photovoltaic rows, approximately 2.59 m from each. The remaining plant row (B25–B30) served as the unshaded control. Plants were transplanted on July 1, 2026 (day 1), into Mainstays Flint planters with manufacturer-listed dimensions of 22.8 cm in diameter and 17.7 cm in height. Organic garden soil was added to fill the remaining volume, and no external plant supports were provided. Plants received approximately 1 L of water per plant each Monday, Wednesday, and Friday. Espoma Organic Garden Tone fertilizer was applied on day 25 at approximately one teaspoon per plant.

Photographs were collected from day 1 to day 66 using an iPhone 16 Pro Max. Each row was photographed on Mondays, Wednesdays, and Fridays from two viewing directions: an approximately 45° oblique view, referred to as “top-view” throughout this study, and a horizontal side view. The camera was positioned approximately 1.3 m from the plant rows, although the distance varied between photographs. The seasonal archive contained 274 row photographs. The transplanting week (July 1–3, days 1–3) is designated as week 0, with subsequent weeks running from Monday to Friday. Before evaluating the models, weeks 4–9 (July 27 to September 4, days 27–66) were selected to cover the period from the week of the first harvest (July 29) through the final harvest (September 4). The primary models used 180 row photographs from this window, comprising 90 top-view and 90 side-view photographs. The imaging schedule provided three photographs per plant per week from each view.

Pods were harvested on days 29, 36, 43, 50, 58, and 66. Only mature pods that were firm and crisp were harvested from day 29 through day 58, except for B27, whose remaining pods were collected on day 36 because of plant mortality. All remaining pods on the other plants were collected on day 66 regardless of maturity. Harvested pods were weighed separately for each plant on the day of harvest using a digital scale with a resolution of 0.1 g. Seasonal harvested pod mass was calculated by summing the recorded harvest masses for each plant across all harvest dates.

## 2.2. Computer vision and yield estimation

Repeated RGB photographs were used to estimate seasonal harvested pod mass for individual plants. Plant canopies were first isolated from the photographs to extract canopy measurements and visual embeddings, with the latter generated using a frozen pretrained DINOv2 image encoder. To obtain plant-level predictors, measurements and embeddings from repeated observations were summarized for each plant. These predictors were then used in two separate models: ordinary least-squares regression with top-view canopy area and side-view greenness, and ridge regression with visual embeddings reduced through principal component analysis. The two models’ predictions were combined using an unweighted mean to obtain the final yield estimate. Measured seasonal harvested pod mass per plant, expressed in grams, provided the target for model training and the reference for evaluating predictions. Figure 1 summarizes the image processing and yield estimation workflow.

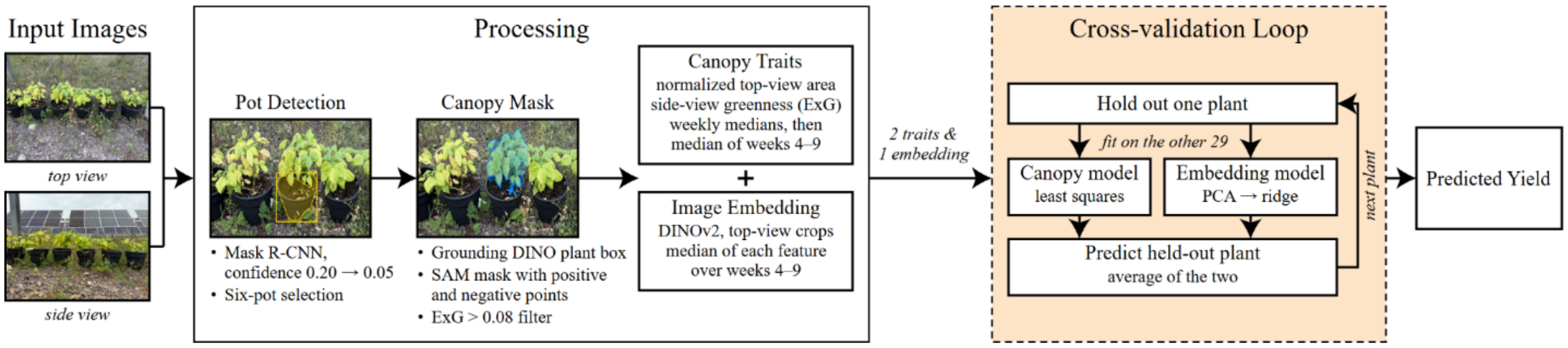

Figure 1. Overview of the workflow for estimating seasonal harvested pod mass from RGB photographs. Pot detection and canopy segmentation defined plant regions for extracting canopy traits and frozen DINOv2 visual embeddings. Observations were summarized for each plant and used in separate canopy and embedding regression models. The two models’ predictions were combined using an unweighted mean. The dashed box illustrates leave-one-plant-out validation. Under leave-one-row-out validation, both models were fitted to the 24 plants in the other four rows.

To identify the plants in the photographed row, pots were first detected using Mask R-CNN (ResNet-50-FPN v2) with COCO-pretrained weights, without further training (He et al., 2017). Detections classified as potted plant, cup, bowl, or vase were considered candidate pots. The initial confidence threshold was 0.20 and was progressively lowered to a minimum of 0.05 when fewer than six pots were detected. Duplicate detections were merged, and boxes truncated by the image boundary were discarded. Candidates were grouped into rows using the vertical position of their lower bounding-box edges. Geometric filtering retained boxes with widths between 0.5 and 2 times the row’s median width and heights of at least 0.45 times the median height of the six tallest candidate boxes. The six pots in the nearest complete row were retained. Figure 2 illustrates the selection of the six pots in the photographed row.

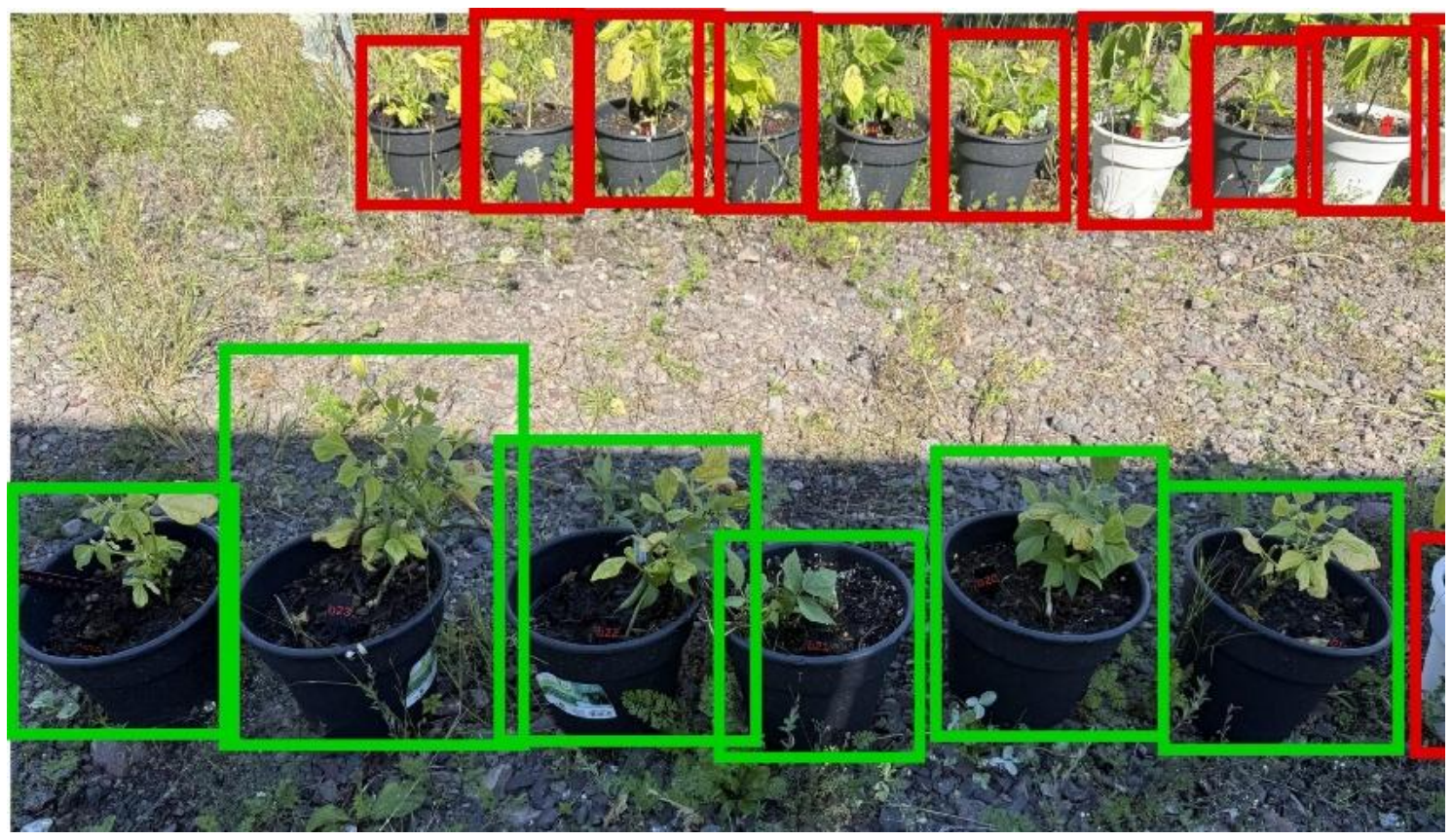

Figure 2. Example of pot selection in a row photograph. Green boxes indicate the six retained foreground pots, while red boxes indicate detections outside the selected set. The retained pots provided reference locations for subsequent plant localization and canopy segmentation.

The detected pots then provided reference locations for finding the corresponding plants. Plant localization and segmentation used images resized to 2,000 pixels along the longer dimension. Grounding DINO Tiny was prompted with “a plant. a potted plant.”, with both box and text thresholds set to 0.2 (Liu et al., 2025). Candidate plant boxes were required to overlap the pot rim by at least 0.6 pot widths and to be no wider than 2.2 pot widths. For top-view photographs, the lower edge of the plant box had to lie between 0.6 pot widths above and 1.2 pot widths below the rim. For side-view photographs, it had to lie within 0.6 pot heights of the pot base. Each pot was assigned the highest-scoring box that met these criteria. When no detection met these criteria, a column 2.5 pot widths wide above the pot was used. These boxes guided segmentation while allowing leaves to extend beyond their boundaries.

Canopy masks were generated using the ViT-B version of the Segment Anything Model (SAM; Kirillov et al., 2023). Each plant box was widened by 0.25 pot-width units and supplied together with positive points at the stem base and box center, and negative points on the pot, above the box, at neighboring stems, and in gaps between pots. Of the three candidate masks returned by SAM, the highest-scoring mask that did not extend excessively beyond the plant box was retained; if none met this criterion, the smallest mask was selected. Pot regions were excluded, and masks were clipped to the plant box widened by 0.5 pot-width units. After closing gaps of up to 15 pixels, only mask regions connected to the stem were retained. Excess-green filtering was applied to exclude nongreen regions (Woebbecke et al., 1995). In this study, pixels were retained only when normalized excess green exceeded 0.08. Overlapping masks were divided midway between the corresponding pot centers. The resulting masks defined the canopy regions used for trait measurements and visual embedding extraction. Image-processing settings were based on pot geometry, comparisons with manually annotated boxes, and visual inspection of image overlays; harvested pod mass was not used to select these settings. To evaluate canopy segmentation, automated canopy masks was compared with 30 manual outlines drawn across five randomly selected top-view photographs. Mask agreement was measured using intersection over union (IoU).

Because camera distance varied between photographs, the width of each plant’s pot provided a local scale reference. Pot width was measured in pixels as the widest horizontal extent of the pot outline after excluding overhanging foliage. Canopy area and width were normalized using the pot width measured in the same image:

$$A_{\text{norm}} = \frac{A_{\text{px}}}{d_{\text{pot}}^{2}} \quad (1)$$

$$W_{\text{norm}} = \frac{W_{\text{px}}}{d_{\text{pot}}} \quad (2)$$

where $A_{\text{px}}$ is canopy mask area in pixels squared, $W_{\text{px}}$ is canopy width in pixels, and $d_{\text{pot}}$ is pot width in pixels. Normalized area and width were expressed in squared pot-width units ($pw^2$) and pot-width units (pw), respectively. The analysis used a reference pot diameter of 22.86 cm (9 in).

Green canopy area and width were measured from each final mask, with width defined as the horizontal span between the leftmost and rightmost green pixels. For each pixel, normalized excess green (ExG) was calculated as:

$$\text{ExG} = \frac{2G-R-B}{R+G+B} \quad (3)$$

where R, G, and B denote the pixel’s red, green, and blue channel intensities, respectively. Greenness was calculated as the mean ExG across the pixels in the final mask. To reduce sensitivity to variation between photographs, these three measurements were summarized separately for each plant and viewing direction. The median was first calculated across photographs within each week, followed by the median of the weekly values over weeks 4–9.

Top-view canopy area and side-view greenness provided the two predictors for the main canopy regression model.

The same masks were also used to prepare images for visual embedding extraction. Each masked canopy was placed on a mid-gray background, and the resulting crop was made square and resized to 224 × 224 pixels. These images were processed using the pretrained DINOv2-base encoder (ViT-B/14), with its weights kept frozen throughout the analysis (Oquab et al., 2024). The class token provided a 768-dimensional feature vector for each image. For each plant, the median was calculated separately for each feature across all top-view photographs from weeks 4–9, producing one embedding vector per plant.

These plant-level predictors were then related to seasonal harvested pod mass using two regression models. The canopy model used ordinary least-squares regression with top-view canopy area and side-view greenness. For the embedding model, principal component analysis reduced the 768 features to the first five principal components, whose scores were used as inputs to ridge regression. The canopy and embedding predictions were combined using an unweighted mean:

$$\hat{y}_{i,\text{combined}} = \frac{\hat{y}_{i,\text{canopy}} + \hat{y}_{i,\text{embedding}}}{2} \tag{4}$$

Here, $i$ identifies the plant, and the subscripts canopy and embedding denote predictions from the two-trait canopy model and the top-view embedding model, respectively. During validation, both models were fitted using the same outer training fold. The combined model was evaluated alongside the individual models using the procedures described in Section 2.3.

### 2.3. Validation and model comparisons

Prediction performance was evaluated using leave-one-plant-out and leave-one-row-out cross-validation. The analysis included 30 plants (B1–B30), with six analyzed plants from each of the five experimental rows. Repeated photographs were summarized into plant-level predictors as described in Section 2.2. In leave-one-plant-out cross-validation, each plant was predicted using a model fitted to the remaining 29 plants. In leave-one-row-out cross-validation, the six analyzed plants from one row were held out together, and the model was fitted to the 24 analyzed plants from the other four rows. These procedures produced one out-of-fold prediction per plant under each validation scheme. In leave-one-plant-out validation, the five other analyzed plants from the same row remained in the training set, allowing predictions to benefit from conditions shared within that row. Leave-one-row-out validation excluded all analyzed plants from the target row and therefore assessed transfer across rows within the same experiment. When a heavily or moderately shaded row was held out, the training set still included the other row with the same shading treatment. Only the unshaded control was represented by a single row.

All models were evaluated using the same plant-level and row-level validation schemes. Before cross-validation, six candidate canopy traits were screened using five study photographs. Based on their correlations with seasonal harvested pod mass, the top-view canopy area and side-view greenness were selected and used those same two traits in every fold. The embedding model at five principal components were fixed to limit model complexity. For the six-trait PLS model, an initial comparison showed that validation performance leveled off at two components, so two were used in the reported analysis. Principal component analysis and regression fitting were restricted to the training plants in each outer fold. For the embedding models, the ridge penalty was selected by leave-one-out cross-validation within those training plants.

For each validation scheme, predicted and measured seasonal harvested pod mass were compared using the correlation coefficient (r) and root-mean-square error (RMSE), with RMSE expressed in grams.

$$\mathrm{RMSE} = \sqrt{\frac{1}{n}\sum_{i=1}^{n}(y_i - \hat{y}_i)^2} \tag{5}$$

Here, $y$ denotes measured seasonal harvested pod mass, and the hat indicates the corresponding out-of-fold prediction. The index $i$ identifies the plant. Both measured and predicted masses were expressed in grams, and $n = 30$ under each validation scheme.

For the primary models and baselines, mean absolute error (MAE), out-of-fold $R^2$, and RMSE as a percentage of mean seasonal harvested pod mass (24.34 g per plant) is also reported. The 95% confidence intervals for r and RMSE using 10,000 bootstrap samples were estimated. Each sample comprised 30 plants drawn with replacement, and each plant retained its original out-of-fold prediction. The 2.5th and 97.5th percentiles were used as interval limits. For paired comparisons, both models on the same resampled plants and calculated the differences in RMSE and r were evaluated. Under leave-one-row-out validation, individual plants from the five study rows were resampled, so the intervals describe variability across plants within this experiment.

Within-row correlation was calculated using the leave-one-plant-out predictions. Within each row, the mean measured mass was subtracted from each plant’s measured mass, and the mean predicted mass was subtracted from each plant’s predicted mass. The resulting paired deviations were pooled across all 30 plants to calculate a single correlation, assessing whether plants with higher measured mass within their row also received higher predictions. A training-mean baseline provided a reference for prediction error by assigning each held-out plant the mean harvested pod mass of the training plants in the corresponding fold. A second baseline predicted each held-out plant’s seasonal harvested pod mass as the mean mass of the five training plants in the same row. This row-mean baseline applied only to leave-one-plant-out validation because holding out an entire row removed all plants from that row from training.

The primary comparison evaluated the two-trait canopy model, the top-view embedding model, and their unweighted mean. Additional comparisons included three single-trait linear regression models, a six-trait partial least-squares regression model with two components (Wold et al., 2001), and a side-view embedding model. Table 1 defines the canopy traits and indicates their use in these models.

**Table 1. Definitions and model use of canopy traits evaluated for seasonal harvested pod mass estimation.**

| Canopy trait | View | Definition | Model use |
| --- | --- | --- | --- |
| Canopy area ($pw^2$) | Top | Green canopy mask area normalized by squared pot width. | Main canopy OLS; six-trait PLS; single-trait regression. |
| Greenness | Side | Mean normalized ExG across pixels in the final canopy mask. | Main canopy OLS; six-trait PLS. |
| Canopy area ($pw^2$) | Side | Green canopy mask area normalized by squared pot width. | Six-trait PLS; single-trait regression. |
| Canopy width (pw) | Side | Horizontal span between the leftmost and rightmost green pixels, normalized by pot width. | Six-trait PLS; single-trait regression. |
| Growth slope ($pw^2$/week) | Side | Slope of weekly normalized canopy area over weeks 3–6. | Six-trait PLS. |
| Plateau week | Side | First week when canopy area reached 90% of its maximum. | Six-trait PLS. |

Note: Area, width, and greenness were summarized for each plant as the median across photographs within each week, followed by the median across weeks 4–9. Growth slope and plateau week were calculated as defined in the table. The main canopy model used top-view area and side-view greenness; the six-trait PLS model used all six traits. Greenness is dimensionless, and plateau week is a week number. pw, pot-width unit; ExG, normalized excess green; OLS, ordinary least-squares regression; PLS, partial least-squares regression.

To examine prediction averaging with these alternative models, two further combinations were evaluated: the unweighted mean of the six-trait canopy model and the top-view embedding model, and the unweighted mean of the two-trait canopy model and the side-view embedding model.

## 2.4. Equipment and software

Computational analyses were performed on a Dell XPS 13 9340 laptop running Windows, equipped with an Intel Core Ultra 7 155H processor (16 cores, 22 threads) and 32 GB of RAM. All image processing and model fitting used the CPU. The laptop cost approximately US$1,200 and processed each photograph in approximately 16 s.

The analysis was implemented in Python 3.12.14. The software environment included PyTorch 2.14.0 (Paszke et al., 2019), torchvision 0.29.0 (TorchVision maintainers and contributors, 2016), transformers 5.17.0 (Wolf et al., 2020), scikit-learn 1.9.1 (Pedregosa et al., 2011), scikit-image 0.26.0 (van der Walt et al., 2014), OpenCV 5.0.0 (Bradski, 2000), NumPy 2.5.3 (Harris et al., 2020), SciPy 1.18.1 (Virtanen et al., 2020), pandas 3.0.5 (McKinney, 2010), and matplotlib 3.11.2 (Hunter, 2007).

All pretrained vision models were used without fine-tuning. Mask R-CNN used torchvision’s MaskRCNN_ResNet50_FPN_V2_Weights.COCO_V1 weights, distributed as maskrcnn_resnet50_fpn_v2_coco-73cbd019.pth (He et al., 2017). Grounding DINO Tiny, SAM ViT-B, and DINOv2-base were loaded from IDEA-Research/grounding-dino-tiny, facebook/sam-vit-base, and facebook/dinov2-base, respectively (Kirillov et al., 2023; Liu et al., 2025; Oquab et al., 2024). EasyOCR 1.7.2 (Kittinaradorn, 2024) was used to read plant-stake labels, using the craft_mlt_25k.pth text-detection weights and english_g2.pth text-recognition weights distributed with that version.

# 3. Results

## 3.1. Yield estimation performance

Across the 30 analyzed plants (B1–B30), mean seasonal harvested pod mass was 24.34 g per plant. The treatment means were 34.73 g per plant under heavy shading, 19.42 g under moderate shading, and 13.40 g in the unshaded control. Under leave-one-plant-out validation, the combined model had an RMSE of 10.2 g under heavy shading, 12.4 g under moderate shading, and 8.1 g in the unshaded control. Under leave-one-row-out validation, the corresponding RMSEs were 11.9, 12.0, and 8.1 g. Under leave-one-plant-out validation, RMSE was 29% of mean harvested pod mass under heavy shading, 64% under moderate shading, and 60% in the unshaded control. The combined model had the lowest RMSE among the models evaluated under both validation schemes. In leave-one-plant-out cross-validation, its predictions were correlated with measured seasonal harvested pod mass at $r = 0.84$, with an RMSE of 10.8 g. The corresponding training-mean baseline had an RMSE of 20.5 g. The row-mean baseline had an RMSE of 19.9 g and a correlation of 0.28 with measured pod mass. Using the leave-one-plant-out predictions, the pooled within-row correlation was 0.78, indicating that predicted and measured mass remained associated after removing their respective row means.

When an entire row was excluded from training, the combined model achieved $r = 0.83$ and an RMSE of 11.3 g, compared with 21.4 g for the training-mean baseline. Relative to leave-one-plant-out validation, holding out a complete row increased RMSE by 0.5 g and reduced the correlation from 0.84 to 0.83. The combined model therefore reduced RMSE by approximately 47% relative to the training-mean baseline under both validation schemes. Figure 3 compares measured and predicted seasonal harvested pod mass for the two individual models and their combined predictions under both validation schemes.

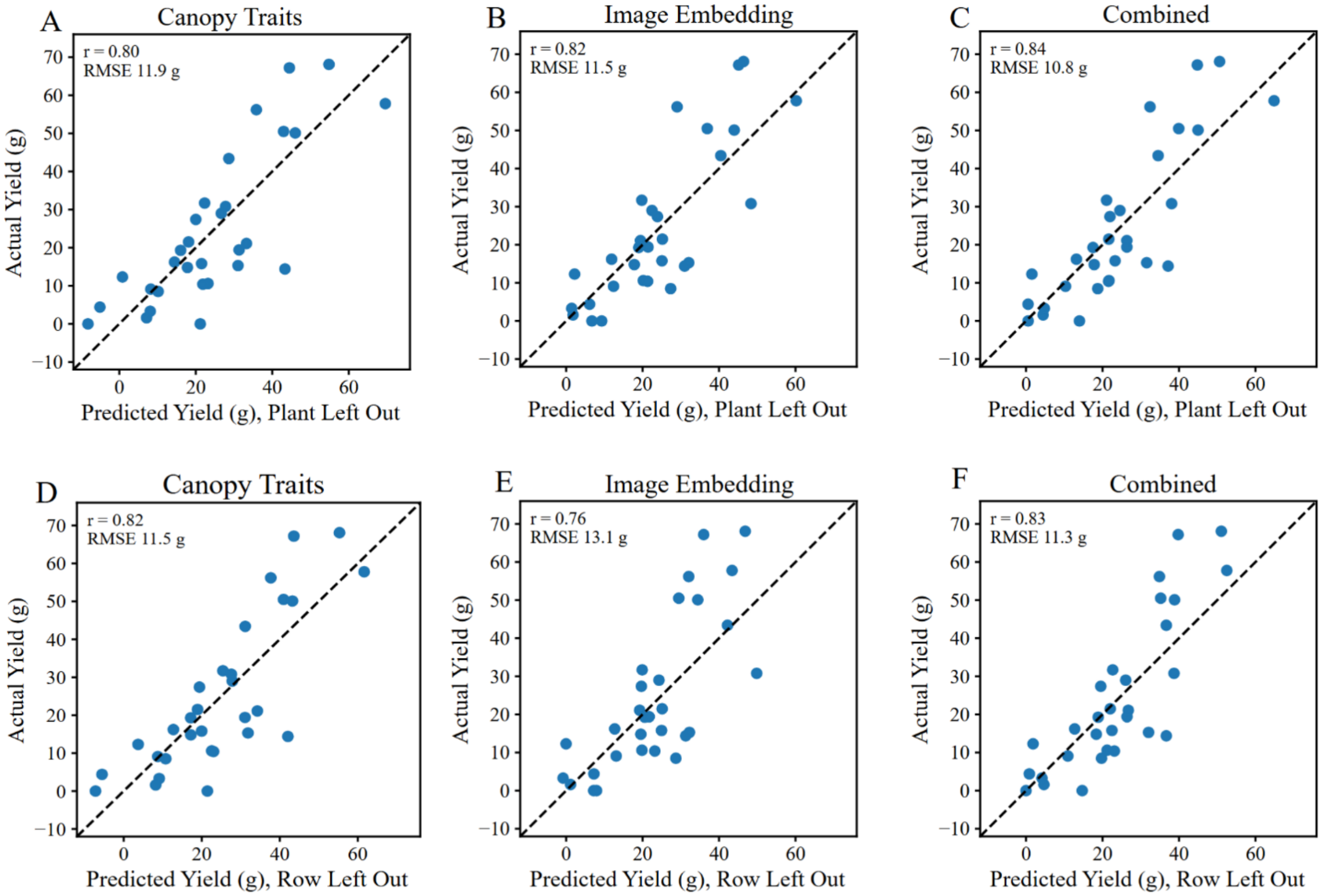

Figure 3. Measured and predicted seasonal harvested pod mass (g) for 30 snap bean plants. Columns show the two-trait canopy model (A, D), the top-view DINOv2 embedding model (B, E), and the unweighted mean of their predictions (C, F). Panels A–C show leave-one-plant-out validation, and panels D–F show leave-one-row-out validation. Each point represents one plant, and dashed lines indicate 1:1 agreement between measured and predicted mass. The correlation coefficient (r) and root-mean-square error (RMSE, g) are reported in each panel.

## 3.2. Model comparisons

The relative performance of the two individual models depended on the validation scheme. Under leave-one-plant-out validation, the top-view embedding model had a lower RMSE than the two-trait canopy model (11.5 versus 11.9 g). The ordering of the two models reversed when an entire row was held out: the canopy model achieved an RMSE of 11.5 g, compared with 13.1 g for the embedding model. Averaging their predictions reduced RMSE by 0.7 g relative to the better individual model under leave-one-plant-out validation and by 0.2 g under leave-one-row-out validation.

Under leave-one-plant-out validation, the combined model reduced RMSE by 1.1 g relative to the canopy model (95% CI −0.4 to 2.5 g) and by 0.7 g relative to the embedding model (−0.9 to 2.2 g). Under leave-one-row-out validation, the corresponding reductions were 0.2 g (−1.4 to 1.8 g) and 1.8 g (0.2 to 3.3 g). Only the comparison with the embedding model under row holdout had intervals entirely above zero for both the reduction in RMSE and the gain in correlation ($\Delta r = 0.077$, 95% CI 0.002 to 0.162).

Top-view embeddings also produced lower errors than side-view embeddings. The side-view embedding model had RMSE values of 14.6 g under leave-one-plant-out validation and 15.7 g under leave-one-row-out validation, compared with 11.5 and 13.1 g, respectively, for top-view embeddings. Combining the side-view embedding model with the two-trait canopy model gave RMSE values of 12.5 and 12.8 g. This combination did not improve on the canopy model alone under either validation scheme.

Among the alternative canopy models, the six-trait partial least-squares model had RMSE values of 12.8 g under leave-one-plant-out validation and 13.1 g under leave-one-row-out validation, both higher than those of the two-trait model. Averaging its predictions with those of the top-view embedding model reduced these errors to 11.1 and 12.0 g, respectively, but the combination using two canopy traits retained the lowest errors. Of the single-trait regressions, top-view canopy area performed best, with RMSE values of 14.3 and 13.9 g under the two validation schemes. Side-view canopy area and width produced larger errors.

Table 2 summarizes the prediction performance of all evaluated models. Table 3 reports confidence intervals, mean absolute error, out-of-fold $R^2$, and normalized RMSE for the primary models and baselines.

**Table 2. Prediction performance for seasonal harvested pod mass across 30 snap bean plants.**

| Model | Plant-out r | Within-row r | Row-out r | Plant-out RMSE (g) | Row-out RMSE (g) |
| --- | --- | --- | --- | --- | --- |
| Mean of two-trait canopy and top-view embedding models | 0.84 | 0.78 | 0.83 | 10.8 | 11.3 |
| Mean of six-trait canopy and top-view embedding models | 0.83 | 0.76 | 0.80 | 11.1 | 12.0 |
| Top-view embedding model | 0.82 | 0.76 | 0.76 | 11.5 | 13.1 |
| Two-trait canopy model | 0.80 | 0.73 | 0.82 | 11.9 | 11.5 |
| Mean of two-trait canopy and side-view embedding models | 0.78 | 0.69 | 0.78 | 12.5 | 12.8 |
| Six-trait canopy model (PLS) | 0.77 | 0.67 | 0.75 | 12.8 | 13.1 |
| Top-view canopy area alone | 0.69 | 0.55 | 0.71 | 14.3 | 13.9 |
| Side-view embedding model | 0.68 | 0.58 | 0.63 | 14.6 | 15.7 |
| Side-view canopy area alone | 0.44 | 0.15 | 0.33 | 17.8 | 18.9 |
| Side-view canopy width alone | −0.04 | −0.27 | −0.38 | 20.7 | 22.8 |
| Training-mean baseline | — | — | — | 20.5 | 21.4 |
| Row-mean baseline | 0.28 | — | N/A | 19.9 | N/A |

Plant-out and row-out denote leave-one-plant-out and leave-one-row-out cross-validation, respectively. Within-row correlations used leave-one-plant-out predictions, with measured and predicted masses centered separately within each row before pooling all 30 plants. The six-trait PLS model used two components. All model combinations used unweighted prediction averages. PLS, partial least-squares regression; r, correlation coefficient; RMSE, root-mean-square error. Dashes indicate values not reported. N/A indicates that the row-mean baseline was unavailable when an entire row was held out.

**Table 3. Prediction error and correlation for the primary models and baselines under plant and row holdout.**

| Model | r [95% CI] | RMSE, g [95% CI] | MAE (g) | Out-of-fold $R^2$ | Normalized RMSE, % |
|---|---|---|---|---|---|
| **Leave-one-plant-out validation** | | | | | |
| Combined | 0.84 [0.72, 0.92] | 10.8 [8.1, 13.3] | 8.6 | 0.70 | 44.4 |
| Top-view embedding | 0.82 [0.68, 0.91] | 11.5 [8.5, 14.2] | 8.9 | 0.66 | 47.2 |
| Two-trait canopy | 0.80 [0.64, 0.90] | 11.9 [9.1, 14.6] | 9.7 | 0.64 | 48.9 |
| Training-mean baseline | — | 20.5 [15.6, 24.8] | 16.9 | −0.07 | 84.2 |
| Row-mean baseline | 0.28 [−0.11, 0.62] | 19.9 [14.6, 25.0] | 15.8 | −0.01 | 81.8 |
| **Leave-one-row-out validation** | | | | | |
| Combined | 0.83 [0.70, 0.92] | 11.3 [8.4, 14.0] | 8.9 | 0.67 | 46.4 |
| Top-view embedding | 0.76 [0.61, 0.87] | 13.1 [10.0, 16.1] | 10.5 | 0.56 | 53.8 |
| Two-trait canopy | 0.82 [0.66, 0.91] | 11.5 [8.6, 14.2] | 9.2 | 0.66 | 47.2 |
| Training-mean baseline | — | 21.4 [16.4, 26.0] | 17.5 | −0.17 | 87.9 |

Values in brackets are 95% confidence intervals. RMSE is root-mean-square error and MAE is mean absolute error. Normalized RMSE is approximated from the reported RMSE as a percentage of mean seasonal harvested pod mass (24.34 g per plant). Dashes indicate unreported correlations. The row-mean baseline applies only to plant holdout because all plants in the target row are excluded from training under row holdout.

### 3.3. Prediction errors

Fewer than six pots were detected in 2 of the 180 photographs (1.1%). Of the 1,040 plant–photo observations assessed for fallback use, 15 (1.4%) required the fixed-column fallback, including 5 of 526 top-view observations and 10 of 514 side-view observations. Across the 30 manually outlined canopies, median canopy-mask IoU was 0.59 (interquartile range 0.46–0.68). Canopy areas measured from the automated and manual masks had a Spearman rank correlation of 0.90. Automated masks tended to extend beyond the manual outlines where weeds, soil, or leaves from neighboring plants were included.

Prediction errors were examined using the leave-one-plant-out predictions from the combined two-trait canopy and top-view embedding model. Five plants accounted for 62% of the total squared prediction error, while the median absolute error was 7.2 g. For neighboring plants B1 and B2, interleaved leaves were not fully separated between the individual canopy masks. Harvested pod mass was underestimated for B2 and overestimated for B1. Their combined predicted mass was 69.6 g, close to the measured total of 70.6 g, despite the errors in the individual predictions.

Other errors were associated with background vegetation and changes in plant condition. B19 was overestimated despite having no harvested pods; its side-view mask included vegetation from the row behind it. For B23, weeds touching the plant in the image remained within the canopy mask. Examples of canopy overlap and the inclusion of background vegetation and weeds in the masks are shown in Figure 4. A different difficulty arose for B27, which had a recorded seasonal harvested pod mass of 12.3 g; all remaining pods were collected on day 36 because of plant mortality. Later photographs showed little remaining canopy despite the pod mass harvested earlier.

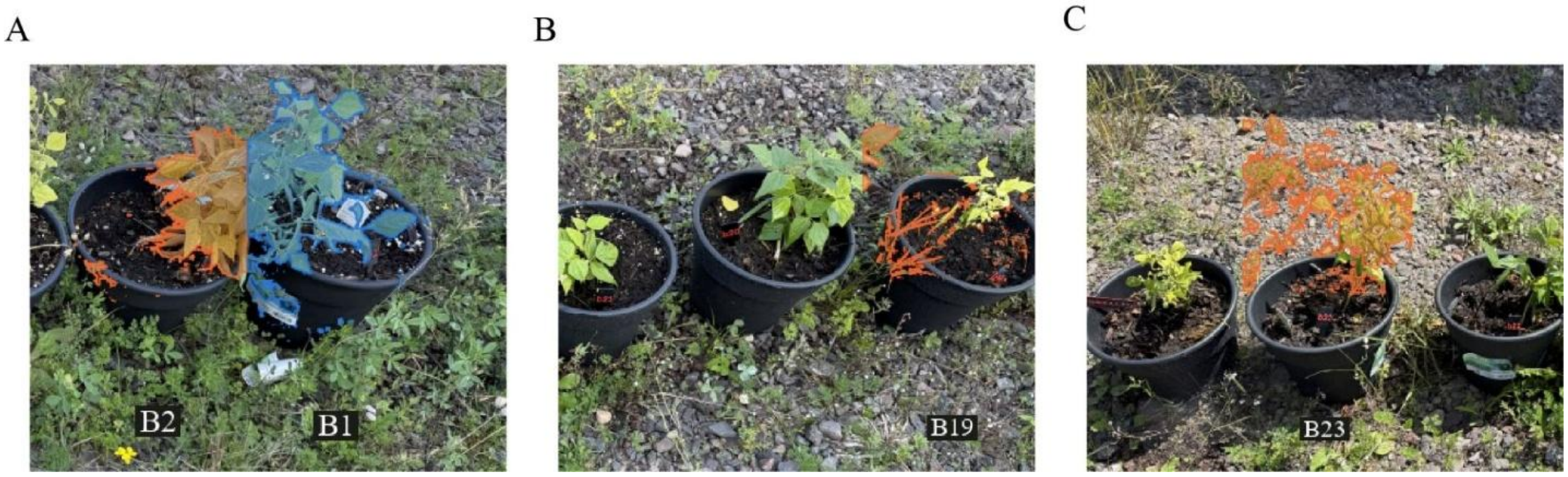

Figure 4. Examples of canopy-segmentation errors associated with individual-plant prediction errors. (A) Overlapping foliage between neighboring plants B1 and B2 complicated their separation into individual canopy masks. Blue and orange overlays indicate the masks assigned to B1 and B2, respectively. (B) Background vegetation was included in the mask assigned to B19. (C) Weeds touching B23 remained within its canopy mask. Colored overlays show automated canopy masks.

# 4. Discussion

## 4.1. Major findings

The results show that repeated RGB photographs supported the estimation of seasonal harvested pod mass for individual snap bean plants within this experiment. Canopy measurements and visual embeddings provided information about yield without requiring explicit pod counting. The combined model reduced RMSE by approximately 47% relative to the training-mean baseline under both validation schemes. Its similar performance when individual plants and complete rows were withheld suggests that the relationship remained useful across the rows represented in this dataset.

This finding builds on earlier work linking snap bean canopy characteristics to harvested yield. Hassanzadeh et al. (2020) reported an RMSE of 3.02 g per plant using greenhouse hyperspectral measurements. Harvested pod mass ranged from 16.65 to 38.35 g per plant in the early-harvest group and from 20.20 to 40.10 g per plant in the late-harvest group. Zhang et al. (2025)

combined LiDAR-derived structural features and multispectral imagery for yield estimation at the sub-plot scale, with a relative RMSE of 0.094 at harvest in the second year of the study. The present study examined cumulative harvested pod mass using repeated handheld RGB photographs and compared canopy measurements with pretrained visual representations. The smartphone supplied the RGB images, and the approximately US$1,200 laptop processed each photograph in about 16 s. Differences in sensing systems, sampling units, harvest definitions, planting type and validation procedures limit direct comparisons of prediction accuracy across these studies.

The use of a frozen image encoder also follows recent work applying DINOv2 representations to pasture biomass estimation with conventional regression models (Tonu et al., 2026). Here, the encoder weights remained unchanged, and model fitting was confined to dimensionality reduction and regression using the available plant-level observations. Averaging the canopy and embedding predictions produced the lowest observed errors, although the improvement over the better individual model was modest: 0.7 g under leave-one-plant-out validation and 0.2 g under leave-one-row-out validation. These results provide limited support for the prediction-averaging hypothesis; a larger independent dataset would be needed to establish whether this benefit is consistent.

The model comparisons further indicate that learned representations should be assessed alongside simple canopy predictors. Top-view embeddings performed better than side-view embeddings, but the two-trait canopy model had lower error than the top-view embedding model when complete rows were withheld. Thus, the value of the embeddings depended on the viewing direction and validation setting. The performance of the two-trait model supports retaining interpretable canopy measurements as a benchmark when evaluating more complex image representations.

## 4.2. Limitations

The analysis was based on 30 plants arranged in five rows that underwent different agrivoltaic partial shading conditions. Repeated photographs provided multiple observations of each plant but did not increase the number of plants with measured seasonal yield. Leave-one-row-out validation assessed predictions for rows excluded from training, while all rows remained part of the same experiment. Performance under this design does not establish transferability to other growing seasons, sites, or cultivars. Validation must reflect the conditions under which a model is intended to be used, including the spatial and temporal structure of the observations (Roberts et al., 2017). Cross-validation estimates can be uncertain in small samples (Varoquaux, 2018), so the small differences between the leading models require confirmation with additional data. Because the yield data was used from this experiment to select the two canopy traits before cross-validation, the reported prediction errors for the canopy and combined models may underestimate their errors on new plants. Differences among rows could reflect both shading and spatial position, including proximity to background vegetation. These influences could not be fully separated in this experiment.

Errors in canopy segmentation also affected the information available for prediction. Overlapping leaves could be assigned to neighboring plants, while weeds and background vegetation could remain within the masks. Because canopy measurements and visual embeddings were derived from the same masked regions, segmentation errors could affect both prediction models. Averaging their outputs cannot be assumed to correct this shared source of error. The B1–B2 example further illustrates how opposing errors in individual-plant predictions can be obscured when predictions are summed.

The reliance on pots as spatial and scale references also limits direct application to other planting arrangements. This approach is particularly well-suited to controlled pot experiments commonly used to test other variables (e.g., agrivoltaic shading studies). Pot-width normalization provided a local size reference, but did not establish invariance to viewing angle or illumination. Green canopy area measured from a photograph represents the visible two-dimensional canopy and remains affected by occlusion and viewing geometry. Applying the workflow to plants grown directly in the ground would require another means of identifying individual plants and establishing image scale.

Greenness measurements may also be affected by changes in illumination and smartphone image processing, including automatic white balance and high-dynamic-range processing. Variation in ExG may therefore reflect image-acquisition conditions as well as plant characteristics.

For the primary models, predictors were summarized over weeks 4–9, so the analysis did not evaluate yield forecasting at a defined time before harvest. The primary models also used median summaries that did not preserve the sequence of growth, harvesting, and decline. B27 illustrates the resulting difficulty: a plant can contribute harvested pod mass before losing most of the canopy visible during the selected imaging period. The reported performance therefore concerns estimation of seasonal harvested mass from the available observations; it does not establish the accuracy of an early-season forecast.

### 4.3. Future work

Future studies should evaluate the workflow using independently collected data from additional growing seasons and sites. The canopy model, embedding model, and their combined predictions should be compared with the training-mean baseline, with preprocessing choices and model settings determined from development data before examining the external test results. This would establish whether the observed benefit of prediction averaging persists under different growing and imaging conditions.

Retaining weekly canopy measurements and embeddings as sequences could preserve information about plant growth and decline that is lost when observations are reduced to median values. To evaluate early forecasting of total seasonal yield, predictions should be made at defined dates before the first harvest, using only photographs available by each date. Dated harvest and plant-condition records would then allow prediction errors to be examined in relation to harvest timing, senescence, and plant loss.

A larger set of manually outlined canopies spanning both camera views and a wider range of weed cover and canopy overlap would extend the five-photograph segmentation assessment. Comparing yield estimates obtained from automated and reference masks would help assess how segmentation errors affect prediction accuracy. More consistent camera positions and additional views could also be tested to determine whether improvements in plant separation and measurement accuracy justify the additional image-collection effort. In agrivoltaic setups, this can be done by positioning cameras on the mechanical infrastructure of the photovoltaic racks. In addition, using automated image capture from a drone, rack-mounted or ground-based robot would better simulate how this technique could be used in large crop areas. Future studies should include a color reference, such as a gray card or color checker, and evaluate standardized camera settings or RAW capture to assess the influence of image processing on greenness measurements.

## 5. Conclusions

This study evaluated the estimation of seasonal harvested pod mass for individual snap bean plants from repeated handheld RGB photographs. The workflow combined predictions from a model using top-view canopy area and side-view greenness with those from a model using frozen DINOv2 visual embeddings. The pretrained vision models required no fine-tuning, and image processing took approximately 16 s per photograph on the laptop CPU. Across 30 plants, the combined model achieved $r = 0.84$ and an RMSE of 10.8 g under leave-one-plant-out validation, and $r = 0.83$ with an RMSE of 11.3 g under leave-one-row-out validation. These errors were approximately 47% lower than those of the corresponding training-mean baselines, but relatively large considering the average harvest is 24.34 g per plant.

Prediction averaging provided a modest improvement over the better individual model, reducing RMSE by 0.7 g when plants were held out and by 0.2 g when complete rows were withheld. The principal error cases involved overlapping canopies, background vegetation within plant masks, and plant decline following earlier harvests. Evaluation across independent growing cycles and sites is needed to establish transferability and determine whether the benefit of combining canopy measurements with visual embeddings persists.

6. **Funding:** This work was supported by the Thompson Endowment and the Natural Sciences and Engineering Research Council of Canada and a Michigan Technological University Research Excellence Seed Grant.

7. **Data Availability Statement:** The row photographs and plant-level harvest records have been uploaded to a Zenodo draft with reserved DOI 10.5281/zenodo.24433940.

8. **Acknowledgments:** The authors would like to thank Rob Waara and Ayush, Michigan Technological University, who supported site access and design of plant layout for the imaging study.

**Conflicts of Interest:** The authors declare no conflicts of interest. The funders had no role in the design of the study; in the collection, analyses, or interpretation of data; in the writing of the manuscript; or in the decision to publish the results.